\documentclass{article}

\usepackage[final,dblblindworkshop]{neurips_2026}
\workshoptitle{New in Machine Learning (NewInML)}

\usepackage[utf8]{inputenc}
\usepackage[T1]{fontenc}
\usepackage{hyperref}
\usepackage{url}
\usepackage{booktabs}
\usepackage{amsmath,amssymb}
\usepackage{microtype}
\usepackage{xcolor}
\usepackage{graphicx}
\usepackage{placeins}
\hypersetup{colorlinks=true,allcolors=blue!55!black}

\newcommand{\bacc}{\operatorname{BAcc}}
\newcommand{\llama}{Llama-3.1-8B-Instruct}
\newcommand{\qwen}{Qwen2.5-7B-Instruct}

\title{Are Correct Causal Answers Decodable Even When Model Behavior Is Weak?}

\author{%
  Mina Mikhael \\
  University of T{\"u}bingen \\
  \texttt{mina.mikhael@student.uni-tuebingen.de}
}

\begin{document}
\maketitle

\begin{abstract}
Does a language model contain a representation of the correct answer to a causal question even when it does not give that answer? Studies have shown that the hidden states of a model encode information that the model does not necessarily output. We test this gap on the Corr2Cause benchmark for two instruction-tuned models, by comparing what linear probes can recover from the hidden states against the models' own answers. From each model's final layer, we extract one hidden state after the premise, the hypothesis, and at the last token of the prompt.
A linear probe is trained on 4,000 balanced training examples to predict the label.
On the test set, hypothesis-end balanced accuracy is 91.2\% for \llama{} and 88.3\% for \qwen{}.
Both results exceed the performance of the models' behavioral answers.
Llama itself predicts No for every test item (50.0\% balanced accuracy), providing a dissociation between the behavior and the representation. This is also seen with Qwen, as its answers are near chance (53\%, 95\% interval 50.6--55.4\%).
These findings show that the answer is available to a linear decoder in both models, even when it is not reflected in their answers.
\end{abstract}

\section{Introduction}

Language models often answer formal causal questions incorrectly \citep{jin2024corr2cause,jin2023cladder,zecevic2023causal}. However, 
an incorrect output does not tell us whether the model failed to represent the answer or failed to turn available representation into behavior. Probing studies report the same kind of gap where hidden states can encode with some accuracy whether a statement is true even when the model's output does not reflect it \citep{burns_discovering_2022,azaria_internal_2023,liu_cognitive_2023,li_inference-time_2023,orgad_llms_2025}.
This distinction provides us with knowledge about whether to improve missing knowledge or improve how knowledge is used.

Linear probes provide a test of availability.
If a simple classifier can recover a label from a hidden state, that label is decodable \citep{alain2016understanding,belinkov2022probing}.
However, decodability does not prove that the model relies on the decoded feature \citep{ravichander2021probing,elazar2021amnesic}.

We ask:
\begin{quote}
When a model reads a correlational premise and is asked about a hypothesis, is the correct answer decodable from its hidden states, even when its own Yes/No behavior is weak?
\end{quote}
We study \llama{} \citep{grattafiori2024llama} and \qwen{} \citep{yang2024qwen25}.
Our main result is
that the correct answer to causal questions is strongly linearly decodable at hypothesis-end in both model families using a linear probe even when the model's yes/no answers are near-chance, and the probe outperforms the tested baselines.
The result forms a dissociation between behavior and representation for Llama and Qwen.

\section{Related work}

\paragraph{Causal reasoning in language models.}
Multiple pieces of work have tried to gauge whether large language models are capable of causal reasoning. Corr2Cause asks whether a causal relation follows from conditional-independence statements, using abstract variables to reduce reliance on world knowledge \citep{jin2024corr2cause}.
CLadder tests broader associational, interventional, and counterfactual reasoning \citep{jin2023cladder}.
Prior studies report mixed performance and sensitivity to prompting in causal tasks \citep{zecevic2023causal,kiciman2023causal,sgouritsa2024prompting}.
These works primarily evaluate model outputs, but we instead compare output behavior with supervised answer decodability inside the same frozen models.

\paragraph{Probing internal representations.}
Linear probes have been used to test what information is accessible in neural representations \citep{alain2016understanding,belinkov2022probing}.
Probe success can reflect either useful model structure or patterns learned by the decoder, so controls are important \citep{pimentel2020information,ravichander2021probing}.
We therefore use a text-only control.

\paragraph{From behavioral tests to internal representations.}
Recent causal benchmarks broaden output-level evaluation beyond Corr2Cause and document failures across causal and graph queries \citep{yu2025causaleval,chen2024clear}.
Separately, studies of world and relational representations show that internal states can contain structured information not obvious from outputs \citep{li2023world,wang2024relational}.
Our study connects these lines of research: it asks whether the Corr2Cause answer is accessible inside the same models whose binary behavior we measure.

\section{Method}

\subsection{Task and data}
We use the official Corr2Cause benchmark \citep{jin2024corr2cause}.
Each example gives all stated statistical relations in a closed system and proposes one causal hypothesis.
The label is 1 only when the hypothesis holds in every causal graph compatible with the premise under the benchmark assumptions. Label 0 means "not necessarily true".

\begin{table}[h]
\caption{A simplified example from the test set. The premise entails that C is a common effect of A and B, so the answer is Yes.}
\label{tab:example}
\centering
\small
\begin{tabular}{p{.16\linewidth}p{.76\linewidth}}
\toprule
Premise & A correlates with C. B correlates with C. A is independent of B. \\
Hypothesis & There exists at least one collider (common effect) of A and B. \\
Gold answer & Yes, the hypothesis is necessarily true. \\
\bottomrule
\end{tabular}
\end{table}

We select 4,000 training rows: 2,000 per label and 400 per retained relation-label combination.
The validation set has 899 rows, and the test set has 968 rows (788 negative, 180 positive).
The five retained relations are collider, confounder, non-child descendant, non-parent ancestor, and parent, while the \texttt{child} relation is excluded because it has no positive training examples.

\subsection{Behavior and representations}
The prompt asks whether the hypothesis is necessarily true and requests only Yes or No. At the last prompt token, \(z_Y\) and \(z_N\) denote the logits for the distinct single-token continuations "Yes" and "No", respectively. The model's forced-choice behavior is determined by
\begin{equation}
 p(Y)=\frac{\exp(z_Y)}{\exp(z_Y)+\exp(z_N)}.
\end{equation}

We predict Yes when \(p(Y) \geq 0.5\) and No otherwise. Then, from the final model layer we retain one state at each of three positions: premise-end, which is the last premise token before the hypothesis, hypothesis-end, which is the last token of the official hypothesis, and the last prompt token, whose next-token logits give \(z_Y\) and \(z_N\).
Hypothesis-end is primary because the model has seen the complete causal problem.
Premise-end is diagnostic: it has not seen the particular hypothesis, so it can reveal premise-level label cues but cannot determine that hypothesis's answer. The last prompt token probes the representation directly before the answer.

\subsection{Fixed answer probe}
For every model and position, we use a StandardScaler and L2 logistic regression on the full hidden state (4,096 dimensions for Llama, 3,584 for Qwen).
The probe target is the Corr2Cause answer \(y\).
Because the held-out labels are imbalanced, the primary metric is balanced accuracy,
\begin{equation}
 \bacc=\tfrac12\left(\frac{TP}{TP+FN}+\frac{TN}{TN+FP}\right).
\end{equation}
We also report ordinary accuracy and AUROC. Moreover, we compute 95\% confidence intervals from 2,000 bootstrap resamples stratified by relation and label.

\subsection{Controls}
We fit a logistic regression baseline using TF-IDF features from the premise and the hypothesis. We fit the vectorizer and the classifier on the same training examples used for the probes. We compare the baseline with the hypothesis-end probe on the same test examples using differences in balanced accuracy and AUROC.

\FloatBarrier

\section{Results}
\begin{table}[h]
\caption{Test ordinary accuracy (Acc.), balanced accuracy (BAcc.) with 95\% stratified bootstrap intervals, and AUROC point estimates.}
\label{tab:main}
\centering
\scriptsize
\setlength{\tabcolsep}{2.25pt}
\renewcommand{\arraystretch}{1.08}
\begin{tabular}{@{}lrrrrrr@{}}
\toprule
& \multicolumn{3}{c}{Llama} & \multicolumn{3}{c}{Qwen} \\
\cmidrule(lr){2-4}\cmidrule(l){5-7}
Method / position
& Acc. & BAcc. [95\% CI] & AUROC
& Acc. & BAcc. [95\% CI] & AUROC \\
\midrule
Model behavior
& .814 & .500 [.500,.500] & .520
& .776 & .530 [.506,.554] & .609 \\

Probe: premise-end
& .600 & .551 [.510,.591] & .608
& .497 & .552 [.512,.589] & .552 \\

\textbf{Probe: hypothesis-end}
& \textbf{.913} & \textbf{.912 [.889,.934]} & \textbf{.967}
& \textbf{.890} & \textbf{.883 [.857,.908]} & \textbf{.956} \\

Probe: last prompt token
& .794 & .775 [.743,.807] & .854
& .827 & .849 [.823,.875] & .921 \\
\midrule

Hypothesis-end TF--IDF
& .742 & .749 [.715,.782] & .841
& .742 & .749 [.715,.782] & .841 \\
\bottomrule
\end{tabular}
\end{table}

\paragraph{Weak behavioral performance.}
Table~\ref{tab:main} shows that Llama predicts No for all 968 test items, giving 81.4\% ordinary accuracy because negatives dominate, but 50.0\% balanced accuracy.
Its AUROC is 0.520 [0.494, 0.544].
Qwen predicts Yes on 87 items and reaches 53\% balanced accuracy [0.506, 0.554] and AUROC 0.609 [0.589, 0.629].

\begin{figure}[t]
  \centering
  \includegraphics[width=\linewidth]{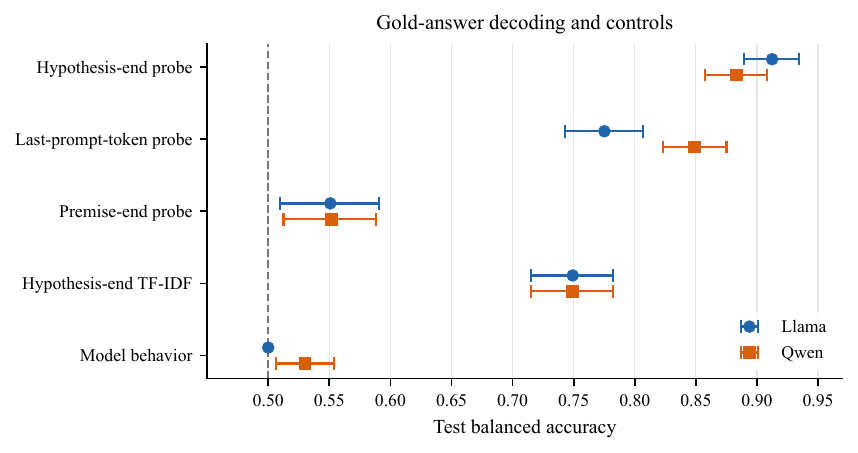}
  \caption{Hypothesis-end probes exceed behavior, the hypothesis-end text control, and premise-end probes. Horizontal bars are 95\% stratified bootstrap intervals, and the dashed line marks 50\%.}
  \label{fig:decoding}
\end{figure}

\begin{figure}[t]
  \centering
  \includegraphics[width=.78\linewidth]{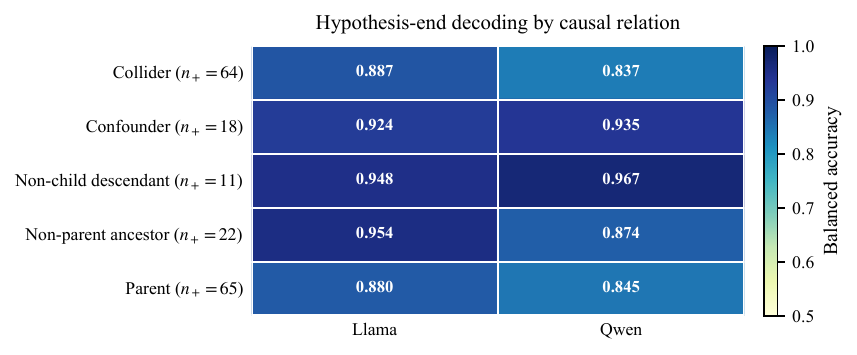}
  \caption{Hypothesis-end balanced accuracy by the causal relation asked about in the hypothesis. \(n_+\) gives positive test examples. Each relation has 193--195 total examples.}
  \label{fig:relations}
\end{figure}

\paragraph{Answers are decodable in both models.}
Hypothesis-end probes reach 91.2\% balanced accuracy for Llama and 88.3\% for Qwen (validation: 90.5\% and 88.0\%). Figure~\ref{fig:relations} shows above-chance point estimates for all five retained relations in both models.

\paragraph{Probes outperform the text baseline.}
The TF-IDF control tests whether the answer can be predicted from the wording of the premise and hypothesis, the same text the model has read at hypothesis-end. This reaches 74.9\% balanced accuracy. The hypothesis-end probe exceeds it by 16.3 percentage points for Llama [12.5, 20.1] and 13.4 points for Qwen [9.3, 17.4].

\paragraph{A dissociation between behavior and representation appears in both models.}
The hypothesis-end probe exceeds model behavior by 41.2 points for Llama [38.9, 43.4] and 35.3 points for Qwen [31.8, 38.8]. This also persists at the last prompt token, where the probe and the model’s Yes/No readout use the same final-layer state. At that position, the probe exceeds the model’s readout by 27.5 balanced-accuracy points for Llama and 31.9 for Qwen. This shows a gap between each model's
answers and the information recoverable from its hidden states. The results provide evidence that the models' final-layer hidden states contain a representation from which the correct answer can be recovered by a linear decoder.

\paragraph{The diagnostic position.}
At premise-end, probes score 55.1\% for Llama and 55.2\% for Qwen.
The hypothesis answer cannot be fully predicted from a state that has not read the hypothesis. The larger hypothesis-end scores (increases of 36.2 and 33.2 points) are consistent with additional answer-specific information.

\FloatBarrier

\section{Discussion and limitations}

The study answers its question positively: after reading the hypothesis, a linear classifier can recover the causal answer from final-layer states in two model families.
For both models, this information is present even when their answers are near chance. This gap shows that the hidden states contain information capable of predicting the correct answer that might not be reflected in the models' outputs.

Several limitations keep the conclusion narrow.
Firstly, the availability of information that can predict the answer does not mean that the models have internal causal representations. Secondly, our analysis is limited to observational probing as we do not intervene on the decoded representation to determine why the dissociation between behavior and representation occurs or whether the decoded information causally affects the models' answers. Thirdly, we study only the final layer and use only linear probes, which is not comprehensive. Finally, the study is only applied to two similarly sized models on only one benchmark.

\section{Future work}

Multiple extensions would make the results more general and insightful, including testing whether the findings hold across more models and benchmarks. The results also motivate more in-depth investigations using interventional methods. Moreover, future work could test whether more detailed aspects of causal structure can be decoded from the models’ internal representations.

\section{Conclusion}

The study asked whether a model's internal states hold information that predicts the correct causal answer based on observational independence data even if the model's yes/no outputs do not provide the correct answer. We found that correct answers are linearly decodable from the final hidden layer of Llama and Qwen after the hypothesis.
The result exceeds a text-only control and replicates across two model families.

\bibliographystyle{plainnat}
\bibliography{references}

\end{document}